\documentclass[10pt,journal,letterpaper]{IEEEtran}
\usepackage{amsmath,amssymb}

\usepackage{graphicx}
\usepackage{booktabs}
\makeatletter
\let\IEEEclassmakecaption\@makecaption
\makeatother
\usepackage{subcaption}
\usepackage{xcolor}
\makeatletter
\let\@makecaption\IEEEclassmakecaption
\makeatother
\usepackage{cite}

\usepackage{amsthm}

\usepackage[hidelinks]{hyperref}

\newtheorem{prop}{Proposition}
\newtheorem{thm}{Theorem}

\newcommand{\R}{\mathbb R}
\newcommand{\Id}{\mathbf I}
\newcommand{\In}{\mathbb I}
\newcommand{\SE}{\mathrm{SE}}

\newcommand{\Ad}{\operatorname{Ad}}
\newcommand{\ad}{\operatorname{ad}}
\newcommand{\Log}{\operatorname{Log}}
\newcommand{\col}{\operatorname{col}}
\newcommand{\diag}{\operatorname{diag}}
\newcommand{\rank}{\operatorname{rank}}
\newcommand{\tr}{\operatorname{tr}}

\newcommand{\norm}[1]{\left\lVert#1\right\rVert}
\newcommand{\Th}{\widehat\Theta}
\newcommand{\Ah}{\widehat A}
\newcommand{\M}{\mathcal M_\Theta}
\newcommand{\G}{\mathcal G}

\begin{document}
\title{Concurrent Learning for Allocation Map Identification in Geometric Adaptive Control of Multirotors}
\author{Ahmed Ali$^{*,1}$, Ayham Alharbat$^{*,1,2}$, Chiara Gabellieri$^{1}$, Antonio Franchi$^{1,3}$%
\thanks{$^1$ Robotics and Mechatronics Department, Electrical Engineering, Mathematics, and Computer Science (EEMCS) Faculty, University of Twente, 7500 AE Enschede, The Netherlands. {\footnotesize ahmed.ali@utwente.nl, schol@r-alharbat.com, c.gabellieri@utwente.nl, schol@r-franchi.eu}}%
\thanks{$^2$ Smart Mechatronics and Robotics Research Group, Saxion University of Applied Sciences, 7513 AB Enschede, The Netherlands.}%
\thanks{$^3$ Department of Computer, Control and Management Engineering, Sapienza University of Rome, 00185 Rome, Italy.}%
\thanks{This work was partially funded by the Horizon Europe research agreement no. 101120732 (AUTOASSESS), NWO OTP AVIATOR, and RAAK-MKB MAESTRO-Drone project (RAAK.MKB21.026).}
\thanks{$^*$ Ahmed Ali and Ayham Alharbat have equally contributed to the work, and both can be
considered first authors.}}
\maketitle
\begin{abstract}
We propose an integral concurrent-learning geometric adaptive law that identifies the unknown allocation map of a fully-actuated multirotor on its natural manifold while the robot tracks a desired SE(3) pose. The law combines tracking and momentum errors with a damped Riemannian Gauss-Newton step computed from records of angular velocity, linear acceleration, and measured rotor speeds. The adaptive law estimates each rotor's thrust direction, effective moment arm, thrust coefficient, and reaction-drag coefficient while respecting their underlying manifolds and the map surjectivity. For constant rotor parameters, we prove local uniform exponential stability of a tube for the tracking and the reference-wrench residual errors during data acquisition. Once this acquired data becomes informative, local uniform exponential convergence of the tracking and allocation map errors to zero, without persistent excitation, results. We evaluate the law in closed-loop simulations with sensor noise and large initial parameter errors ranging from 53\% to 95\%. After only 5~s of adaptation, the maximum relative error across all rotor parameters has decreased by 93.5\% for the omnidirectional Octarotor and by 99.0\% for the fully actuated Hexarotor while the tracking errors fall below 1~cm and $1^\circ$ within 0.851~s for the Octarotor and 1.016~s for the Hexarotor from the adaptation start.
\end{abstract}
\section{Introduction}
\label{sec:allocation-identification-introduction}

Fully actuated multirotor aerial vehicles (MAVs) can exert a lateral force while maintaining a prescribed orientation.
This property allows an aerial robot, for example, to press against a surface while sliding along it~\cite{veenstra}. To generate such forces and moments, the allocator computes the rotor commands using the linear map \(u\mapsto Au\) from squared rotor speeds to body wrench. Each column of this map \(A\) depends nonlinearly on these parameters: the corresponding rotor's thrust direction, effective moment arm, thrust coefficient, and reaction-drag coefficient, which have to satisfy certain physical admissibility constraints forming the natural manifold to which they belong~\cite{ali}.

\begin{figure}[!t]
  \centering
  \includegraphics[width=0.9\columnwidth]{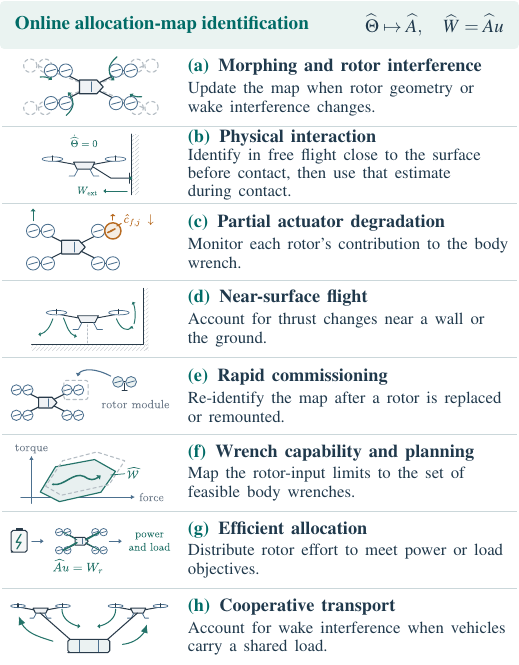}
  \caption{Potential applications of obtaining the true allocation map online.}
  \label{fig:allocation-applications}
\end{figure}

This map is difficult to precisely model in practice due to mechanical imperfections and complex aerodynamic interference altering its aforementioned rotor parameters, degrading the task performance. While accurate pose tracking alone need not identify \(A\), as demonstrated in the geometric adaptive control developed in \cite{ali}, sensorless admittance schemes generally require an accurate allocation to achieve satisfactory contact \cite{alharbat2025external}. During contact, a wrench observer may attribute the allocation uncertainty to an external force~\cite{veenstra}. Hence, a map identified online can serve both the allocator and the contact-wrench observer in physical interaction tasks. Furthermore, as depicted in Fig.~\ref{fig:allocation-applications}, having accurate $A$ estimates online during operation can improve the performance in many applications.

Several attempts to address this allocation mismatch exist. Using offline batch optimization, in~\cite{SpaansEtAl2024}, they fit an allocator to free-flight data whereas~\cite{veenstra} identifies wrench maps at several hover attitudes. However, they calibrate offline and fit only the net wrench, whereas power-efficient allocation needs individual parameters such as the drag coefficient, which proximity effects, wind, and rotor interference alter in flight. Moreover,~\cite{FalconiEtAl2018} estimates one effectiveness factor per rotor without distinguishable aerodynamic coefficients, assuming the direction of each allocation column fixed, while \cite{FloresEtAl2026} establishes tracking under uncertain rotor poses, without yielding the true allocation map. Our work~\cite{ali} adapts the map online on its manifold, but guarantees tracking only, so different maps can reproduce the same reference wrench.

Neural networks~\cite{jiahao2021knowledge,shi2019neural,bauersfeld2021neurobem} and Gaussian processes~\cite{torrente2021data} have been used to augment first-principles models with learned residual dynamics~\cite{saviolo2023learning} for trajectory tracking~\cite{chee2022knode} and external-wrench estimation~\cite{alharbat2025external}.
Although some models admit online updates~\cite{jiahao2023online}, these methods often require extensive training data and offline retraining when flight conditions change, offer stability or convergence guarantees only under restrictive assumptions on the learned dynamics, and yield residuals whose physical consistency is difficult to verify for individual rotors. On the other hand, adaptive control with concurrent learning employs a finite history of informative data to recover unknown parameters~\cite{chowdhary} with closed-loop stability guarantees, motivating its use in our proposed framework. 

This work addresses the online identification of the complete allocation map and of every rotor's physical parameters during accurate full-pose tracking. To the best of our knowledge, no existing method guarantees convergence of all individual rotor parameters online while respecting their manifolds, with closed-loop stability, and without persistent excitation. We close this gap by augmenting the tracking- and momentum-driven adaptive law of~\cite{ali}, which guarantees accurate tracking only, with an integral concurrent-learning term~\cite{parikh} on the tangent space of the parameter manifold. Its damped Riemannian Gauss-Newton direction~\cite{absil} is computed from gyroscope, accelerometer, and rotor-speed measurements, and the estimated map feeds the allocator of Sec.~\ref{sec:control}. For constant rotor parameters, Sec.~\ref{sec:convergence} proves local uniform exponential convergence to a bounded tube during acquisition, even for an empty or rank-deficient history, and to zero of the tracking, momentum-observer, allocation-map, and rotor-parameter errors once the retained inputs span the rotor-input space, a finite-time rank condition instead of persistent excitation. Simulations of an omnidirectional Octarotor and a fully actuated Hexarotor with disturbances and noise (Sec.~\ref{sec:sim}) confirm our findings.

\section{Dynamical Model}\label{sec:model}
\subsection{Rigid-body dynamics and rotor parameter manifold}
\begin{figure}[!t]
\centering
\includegraphics[width=0.9\columnwidth]{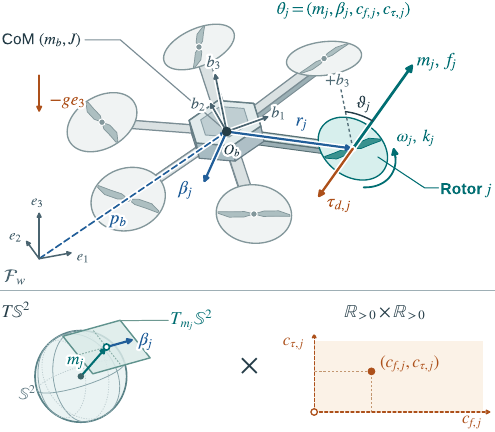}
\caption{A generic multirotor with body axes $b_i=R_b e_i$ at the CoM $O_b$. Each rotor's wrench is expressed in body coordinates and taken about the CoM.}
\label{fig:rotor-geometry}
\end{figure}

Let $g_b=(R_b,p_b)\in\SE(3)$ be the CoM pose expressed in the world frame. The left-trivialized twist is the body-frame velocity $V_b=(g_b^{-1}\dot g_b)^\vee=\col(\omega_b,R_b^\top\dot p_b)$. As in \cite{ali}, let $r_j$ be the position of rotor $j$ relative to the CoM, $m_j\in\mathbb S^2$ its positive thrust direction, and $k_j\in\{-1,1\}$ its known spin sign. Define $\beta_j=r_j\times m_j\in T_{m_j}\mathbb S^2$ and $u_j=\omega_j|\omega_j|$, with $\omega_j$ the signed rotor speed. For $n$ the number of rotors and $c_{f,j},c_{\tau,j}>0$, the thrust and drag coefficients, respectively, the parameter manifold is $\M=(T\mathbb S^2\times\R_{>0}^{2})^n$, where $\Theta=(\theta_1,\ldots,\theta_n) \in \M$ with $\theta_j=(m_j,\beta_j,c_{f,j},c_{\tau,j}) \in T\mathbb S^2\times\R_{>0}^{2}$ for rotor $j$, and $\operatorname{dim}(\M)=6\times n$. The dynamics is thus
\begin{equation}
\begin{aligned}
 \dot g_b&=g_b\widehat V_b,\;
 \In\dot V_b=\ad_{V_b}^{\top}\In V_b+W_{\rm grav}(g_b)+A(\Theta)u
\end{aligned}\label{plant}
\end{equation}
where $m_b$ is the MAV mass, $J$ its angular moment of inertia with $\In=\diag(J,m_b\Id_3)$, $e_3=(0,0,1)^\top$, $W_{\rm grav}(g_b)=\col(0,-m_b g R_b^\top e_3)$, and $g$ is gravitational acceleration. The maps $\widehat{\cdot}$ and ${\cdot}^\vee$ are isomorphisms from $\R^6$ to $\mathfrak{se}(3)$. We use $\ad_X Y=[\widehat X,\widehat Y]^\vee$ and $\Ad_gX=(g\widehat Xg^{-1})^\vee$ where $X,Y \in \R^6$. The allocation map $A(\Theta): \M \to  \mathcal C_A \subset \R^{6\times n} $, where
$\mathcal C_A=\Bigl\{A=[a_1\ \cdots\ a_n]\in\R^{6\times n}, {\small{a_j=\begin{bmatrix}a_{\tau,j}\\a_{f,j}\end{bmatrix}=\begin{bmatrix}c_{f,j}\beta_j-k_jc_{\tau,j}m_j\\c_{f,j}m_j\end{bmatrix}}}:\;
-k_j a_{\tau,j}^\top a_{f,j}>0 \; \forall j=1 \cdots n\}
$. As Fig.~\ref{fig:rotor-geometry} illustrates, moving the hub along $m_j$ leaves its thrust moment unchanged because $(r_j+\ell m_j)\times m_j=\beta_j$. The unique and smooth inverse of this map is given by $c_f=\norm{a_f},\; m=a_f/\norm{a_f},\;
 c_\tau=-k (a_f/\norm{a_f})^\top a_\tau,\; \beta=P_m a_\tau/\norm{a_f}$, where $P_m=\Id_3-(a_f/\norm{a_f})(a_f/\norm{a_f})^\top$, making $A(\Theta)$ a global diffeomorphism. 

\subsection{Parameter metric and allocation map differential}
We recall the product metric introduced in~\cite{ali}. Along a parameter curve, write a tangent vector as $X_j=(\xi_j,\zeta_j,\delta c_{f,j},\delta c_{\tau,j})\in T_\Theta\M$, with $\xi_j=\dot m_j$ and $\zeta_j=P_{m_j}\dot\beta_j$. Both vectors belong to $m_j^\perp$ and $\dot\beta_j=\zeta_j-m_j\beta_j^\top\xi_j$. The metric is given by
{\small{\begin{equation}
\begin{aligned}
g_\Theta(X,X)=\sum_j\bigg(\gamma_m\norm{\xi_j}^2+\gamma_\beta\norm{\zeta_j}^2+\frac{\gamma_f}{c_{f,j}}\delta c_{f,j}^2+
 \frac{\gamma_\tau}{c_{\tau,j}}\delta c_{\tau,j}^2\bigg),
\end{aligned}\label{metric}
\end{equation}}}
where the four $\gamma$ weights are positive. The associated inner product is denoted by $g_\Theta$. For the differential $DA_\Theta$, the metric adjoint $DA_\Theta^*$ satisfies $g_\Theta(DA_\Theta^*Z,X)=\langle Z,DA_\Theta[X]\rangle_F$, where $\langle Z,Y\rangle_F=\tr(Z^\top Y)$ with $X\in T_\Theta\mathcal M_\Theta$,
$Y,Z\in\R^{6\times n}$. For one rotor, the differential
$DA_\Theta$ maps
$X=(\xi,\zeta,\delta c_f,\delta c_\tau)$ to
$DA_\Theta[X]=\operatorname{col}(\delta a_\tau,\delta a_f)$,
where $\xi,\zeta\in T_m\mathbb S^2$ and
$\delta\beta=\zeta-m(\beta^\top\xi)$, by 
$\delta a_f=c_f\xi+m\,\delta c_f$, and $\delta a_\tau=c_f\zeta-c_f m(\beta^\top\xi)-k c_\tau\xi+\beta\,\delta c_f-km\,\delta c_\tau$.

\section{Control Architecture}\label{sec:control}
\begin{figure}[!t]
\centering
\includegraphics[width=0.89\columnwidth]{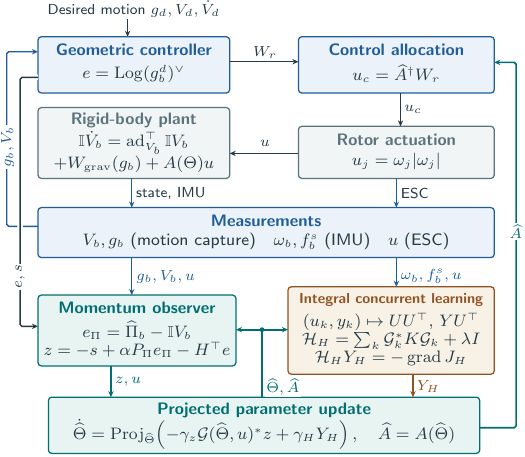}
\caption{Closed-loop signal flow. The allocator uses $\widehat A$ and the plant uses $A(\Theta)$. The observer, history records and adaptive law use the measured input $u$ with the concurrent learning law utilizing each completed record during acquisition and the retained history thereafter.}
\label{fig:identification-loop}
\end{figure}

\subsection{Geometric tracking controller and control allocation}
 Let $g_d(t)\in C^2$ be a desired smooth pose trajectory in $SE(3)$. Its twist is computed as $V_d=(g_d^{-1}\dot g_d)^\vee$. On the principal logarithm chart, define $ g_b^d=g_d^{-1}g_b,\;  e=\Log(g_b^d)^\vee,\;
 V_d^b=\Ad_{(g_b^d)^{-1}}V_d,\;  e_V=V_b-V_d^b,\;
 \mu_r=V_d^b-K_e e,\; s=V_b-\mu_r$. Let $K_e\succ0$ and $K_s\succeq k_s\Id_6$, $k_s>0$, be constant symmetric gains. Following \cite{ali}, we recall that the wrench reference and its minimum-norm allocation are computed as
\begin{equation}
\begin{aligned}
 W_r&=\In(\dot\mu_r+\nabla_{V_b}\mu_r)-W_{\rm grav}(g_b)-K_s s,\\
 u&=\Ah^\dagger W_r,\qquad\Ah^\dagger=\Ah^\top(\Ah\Ah^\top)^{-1}
\end{aligned}\label{control}
\end{equation}
where $\nabla_X Y$ is the left-trivialized Levi-Civita connection for $\In$ \cite{bullo} given by  $2\In\nabla_X Y=\In\ad_XY-\ad_X^\top\In Y-\ad_Y^\top\In X$, and $\Ah$ is the full-rank estimate of the allocation map produced by the parameter update law~\eqref{update}. The feedforward derivative of $\mu_r$ in~\eqref{control} is evaluated analytically as $\dot\mu_r=\Ad_{(g_b^d)^{-1}}\dot V_d-\ad_{V_b}V_d^b-K_e\dot e$, where $\dot e=J_r(e)^{-1}((g_b^d)^{-1}\dot g_b^d)^\vee$ with $J_r(e)$ being the right SE(3) Jacobian.
\subsection{Instantaneous and history information for the update law}
The instantaneous signal driving the update law in \cite{ali} is composed from tracking and momentum prediction errors, which is given by
$z=-s+\alpha P_\Pi e_\Pi-H^\top e$, where $e_\Pi=\widehat\Pi_b-\Pi_b$ is the momentum observer error produced by $\dot{\widehat\Pi}_b=\ad_{V_b}^\top\Pi_b+W_{\rm grav}(g_b)+\Ah u-L_\Pi e_\Pi$ with $\Pi_b=\In V_b$, $L_\Pi=\ell_\Pi\Id_6$, $\ell_\Pi>0$, $P_\Pi\succ0$, and $\alpha>0$, and $H\in\R^{6\times6}$ is a gain matrix. This observer uses measured states and the applied rotor input. To promote convergence to the true allocation, we propose to augment the adaptive law in \cite{ali} with an integral concurrent learning term \cite{parikh} constructed from recorded onboard sensor data collected in a history $\mathcal H_N=\{(u_k,y_k)\}_{k=1}^{N}$ where $N$ is its length, and $h>0$ is the fixed duration of any $k$-th record. On a window $[t_k,t_k+h]$, denote its mean by $\langle\cdot\rangle_k$ and its endpoint increment by $\Delta_k$. Integrating Newton-Euler dynamics gives the $k$-th record $(u_k,y_k)$ in the history $\mathcal H_N$ as $u_k=\langle u\rangle_k$, and $y_k=\begin{bmatrix}J\Delta_k\omega_b/h+\langle\omega_b\times J\omega_b\rangle_k\\ m_b\langle f_b^s\rangle_k\end{bmatrix}$, where $f_b^s=R_b^\top(\ddot p_b+ge_3)$ is the body specific force at the CoM. The record needs only $\omega_b$ and $f_b^s$, and the applied rotor inputs $u$, which an onboard IMU and ESC telemetry can provide on a physical robot. For constant $\Theta$, exact measurements and integration, each record
satisfies $y_k=A(\Theta)u_k$. For the same \(A(\Theta)\) to describe all retained records in a history, \(\Theta\) must remain constant throughout their acquisition.

Let $U=[u_1\ \cdots\ u_N]$ and $Y=[y_1\ \cdots\ y_N]$.
A single input $u$ reveals only $(\Ah-A(\Theta))u$ whereas, for exact records, $\Ah U-Y=(\Ah-A(\Theta))U$. If $\Ah U=Y$, the maps agree on all linear combinations $v=Ua\in\operatorname{im}U$ of recorded inputs, since $\Ah v=Ya=A(\Theta)v$. They can differ outside this span. Thus the history makes every column of $A$ uniquely identifiable if and only if $\rank U=n$, even after excitation ends. Observe that, with fixed $K=\diag(K_\tau,K_f)\succ0$, the cost $J_H(\Th)=\tfrac12\norm{K^{1/2}(\Ah U-Y)}_F^2$ is convex in $\Ah$. For $\rank U=n$, $J_H(\Th)\ge\tfrac12\lambda_{\min}(K)\sigma_n(U)^2\norm{\Ah-A(\Theta)}_F^2$. Its global minimum is attained if and only if $\Ah=A(\Theta)$, equivalently $\Th=\Theta$ by injectivity of the diffeomorphism $A$.
\subsection{Damped Gauss-Newton concurrent learning}
For a given $u\in \R^n$, $z\in \R^6$, $\Th \in \M$, and $X \in T_{\Th}\M$, the differential of $\Th\mapsto A(\Th)u$
is $\G(\Th,u):T_{\Th}\mathcal M_\Theta\to\R^6$, given by
\(
 \G(\Th,u)X=DA_{\Th}[X]u
\), whereas
its metric adjoint is
$\G(\Th,u)^*:\R^6\to T_{\Th}\mathcal M_\Theta$
and computed by 
\(
 \G(\Th,u)^*z=DA_{\Th}^*[zu^\top]
\). Let $\lambda>0$ be the damping. Then, the Riemannian Gauss-Newton model~\cite{absil} for the
weighted history cost $J_H$ defines the tangent velocity
$Y_H\in T_{\Th}\mathcal M_\Theta$ as the unique solution of $\left(\sum_{k=1}^{N}\G(\Th,u_k)^*K\G(\Th,u_k)+\lambda\Id\right)Y_H=-\operatorname{grad}J_H(\Th)$, where $\operatorname{grad}J_H(\Th)=DA_{\Th}^{*}\!\left[K(\Ah U-Y)U^\top\right]$. Note that this gradient requires only
$UU^\top=\sum_{k=1}^{N}u_ku_k^\top$ and
$YU^\top=\sum_{k=1}^{N}y_ku_k^\top$, which are accumulated recursively from $(u_k,y_k)$ without retaining the whole $U,Y$. To preserve a desired spectral bounds on the estimate evolution, we use the Riemannian projection described in Lemma 2 of~\cite{ali}, denoted here by $\operatorname{Proj}_{\Th}(X)\in T_\Theta\M$. The following proposition gives the augmented adaptive law and its closed-loop system. 

\begin{prop}[Geometric controller and intrinsic adaptive law]\label{p:law}
Let $\gamma_z,\gamma_H>0$ and set the adaptive law $\dot{\Th}\in T_{\Th}\M$ as 
\begin{equation}
 X^0=-\gamma_z\G(\Th,u)^*z+\gamma_HY_H,\quad
 \dot{\Th}=\operatorname{Proj}_{\Th}(X^0).\label{update}
\end{equation}
Then, the controller~\eqref{control} and the adaptive update~\eqref{update} yield the closed-loop tracking dynamics
\begin{equation}
\begin{aligned}
 \dot e&=\mathcal J(g_b^d)(s-K_e e),\\
 \In(\dot s+\nabla_{V_b}s)&=-K_s s-\rho,\; \dot e_\Pi=-L_\Pi e_\Pi+\rho,
\end{aligned}\label{track}
\end{equation}
where $\rho=(\Ah-A(\Theta))\Ah^\dagger W_r$. The projected velocity is tangent to $\M$, preserves the desired spectral bounds, and its $\Th(t)$ evolves on $\M$.

Moreover, for any fixed collection of available records, including
rank-deficient histories, $Y_H$ is uniquely defined and satisfies
\(
 \mathrm dJ_H(\Th)[Y_H]
 =-\sum_{k=1}^{N}
   \bigl\|K^{1/2}\G(\Th,u_k)Y_H\bigr\|^2
-\lambda\|Y_H\|_{\Th}^2
 \le0,
\)
with equality if and only if
$\operatorname{grad}J_H(\Th)=0$, equivalently $Y_H=0$. This condition always holds for an empty history. If additionally $Y=A(\Theta)U$ and $\rank U=n$, equality holds if and only if $\Th=\Theta$.
\end{prop}
\begin{proof}
Direct substitution of the controller and observer equations,
using $e_V=s-K_e e$, yields~\eqref{track}.
For admissible initial estimates, tangency, preservation of the spectral bounds, and evolution on $\M$ follow from the properties established in~\cite[Proposition~2 and Lemma~2]{ali}.

Now, set $\G_k:=\G(\Th,u_k)$ and
\(
 \mathcal H_H:=\sum_{k=1}^{N}\G_k^*K\G_k+\lambda\Id.
\)
Since $K\succ0$ and $\lambda>0$, it results $\mathcal H_H>0$, independently of the history rank $\rank U$. Thus
$\mathcal H_HY_H=-\operatorname{grad}J_H(\Th)$ uniquely defines
$Y_H$. Taking its $g_{\Th}$-inner product with $Y_H$ gives the descend identity
\(
 \mathrm dJ_H(\Th)[Y_H]
:=-\langle\mathcal H_HY_H,Y_H\rangle_{\Th}
 =-\sum_{k=1}^{N}\|K^{1/2}\G_kY_H\|^2
   -\lambda\|Y_H\|_{\Th}^2\le0.
\)
which is zero only when $Y_H=0$, equivalently
$\operatorname{grad}J_H(\Th)=0$. For an empty history, it is immediate that $J_H\equiv0$, making $Y_H=0$. Finally, for exact records, i.e. $Y=A(\Theta)U$, the gradient becomes
\(
 \operatorname{grad}J_H(\Th)
 =DA_{\Th}^*\!\left[K(A(\Th)-A(\Theta))UU^\top\right]
\), which vanishes iff $\Ah=A(\Theta)$, equivalently $\Th=\Theta$, since the adjoint $DA_{\Th}^*$ is
invertible, being a linear isomorphism, due to the allocation map $A$ being a diffeomorphism, $K\succ0$ and $\rank U=n$.
\end{proof}
Fig.~\ref{fig:identification-loop} shows the block diagram of the proposed architecture.

\section{Convergence Analysis}\label{sec:convergence}
Let $\widetilde A=\Ah-A(\Theta)$, $x=\col(e,s,e_\Pi)$ and $\xi=\col\bigl(x,h(t,\Th,\Theta)\bigr)$ with $h(t,\Th,\Theta):=\widetilde A\Ah^\dagger W_r^\star(t)$ where $W_r^\star$ is the equilibrium value of $W_r$. The following theorem proves convergence properties of the closed-loop error signals. 

\begin{thm}[Local exponential stability]
\label{thm:convergence}
Consider the coupled system~\eqref{track}-\eqref{update} with constant $\Theta$, exact records, fixed $K\succ0$, and $\gamma_z,\gamma_H,\lambda>0$. Assume the uniform bounds stated below, the compact admissibility, the domain and gain conditions of~\cite[Sec.~VIII-F]{ali}, and an inactive projection along solutions, i.e. $\dot\Th=X^0$.

For initial conditions satisfying $\max\{\mathcal V_\perp(\xi(0)),0\le R_{\rm acq}<\infty\}<\overline{\mathcal V}>0$, where $\{\xi:\mathcal V_\perp(\xi(t))=\frac12\xi^\top\mathcal P_{x,\eta}\xi\le\overline{\mathcal V}\}$ lies in the considered local neighborhood with $\mathcal P_{x,\eta}\succ0$, the acquisition tube $\mathcal T_{\rm acq}:=\{\xi:\mathcal V_\perp(\xi)\le R_{\rm acq}\}$ is locally uniformly exponentially stable for the $\xi$-system. In particular, there exist $C_{\rm acq}\ge1$ and $\mu_{\rm acq}>0$ such that $\operatorname{dist}(\xi(t),\mathcal T_{\rm acq})\le C_{\rm acq}e^{-\mu_{\rm acq}t}\operatorname{dist}(\xi(0),\mathcal T_{\rm acq})$ for all $t\ge0$, where $\operatorname{dist}$ is Euclidean distance. The tracking errors $x(t)$ and wrench residual $h(t)$ are uniformly bounded from the initial time, including for empty or rank-deficient histories.

If an informative history is retained unchanged from some finite $t_H$, then the zero-error solution $(x(t),\Th(t))=(0,\Theta)$ is locally uniformly exponentially stable for $t\ge t_H$. In particular, there exist $r>0$, $C\ge1$, and $\mu>0$, independent of $t_H$, such that $\norm{x(t)}+d_{\M}(\Th(t),\Theta)\le Ce^{-\mu(t-t_H)}\bigl(\norm{x(t_H)}+d_{\M}(\Th(t_H),\Theta)\bigr)\forall t\ge t_H$, whenever $\norm{x(t_H)}+d_{\M}(\Th(t_H),\Theta)<r$, where $d_{\M}$ denotes the Riemannian distance on $\M$.
\end{thm}
\begin{figure*}[!t]
\centering
\begin{subfigure}[t]{0.5\textwidth}
  \centering
  \caption{Omnidirectional Octarotor}\label{fig:omni}
  \includegraphics[width=\linewidth]{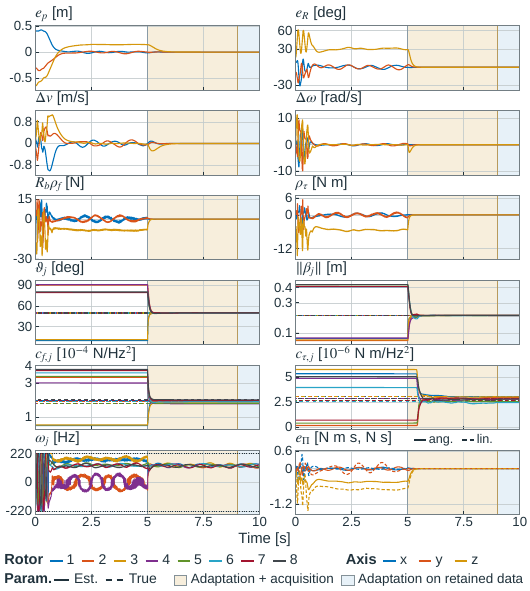}
\end{subfigure}\hfill%
\begin{subfigure}[t]{0.5\textwidth}
  \centering
  \caption{Fully actuated Hexarotor}\label{fig:fiber}
  \includegraphics[width=\linewidth]{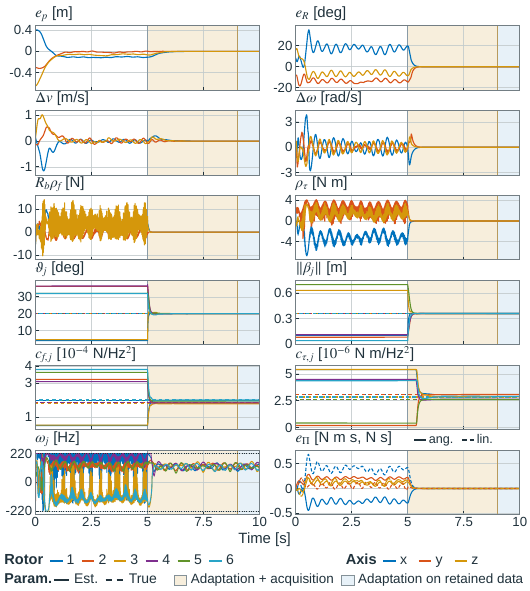}
\end{subfigure}
\caption{Closed-loop simulations for (a) the Octarotor and (b) the Hexarotor. Adaptation starts at $5$~s and history acquisition ends at $9$~s. Parameter estimates are solid and true values are dashed. For $e_\Pi$, solid and dashed lines denote angular and linear momentum errors, respectively.}
\label{fig:simulations}
\end{figure*}

\begin{proof}
The proof is split into two parts: the first when the history is not informative or empty, and the second when it becomes informative. For the first part, we use the Lyapunov storage of~\cite[Eq.~(17)]{ali}. Since the added history velocity $Y_H$ in the concurrent learning term~\eqref{update} contributes $\gamma_HD_{\Th}h[Y_H]$ to $\dot\eta$, where $\eta=h$, the derivative satisfies $\dot{\mathcal V}_\perp(\xi(t))\le-\frac{q_\epsilon}{2c_2}\bigl(\mathcal V_\perp(\xi(t))-R_{\rm acq}\bigr)$, where $\norm{Y_H}_{\Th}\le\Delta_A/\sigma_D$ and the acquisition-tube level is $R_{\rm acq}:=\frac{c_2b_d^2}{q_\epsilon^2}\left(d_0\ell_w+\frac{\gamma_Hb_h\Delta_A}{\sigma_D}\right)^2$. Here $c_2,b_d>0$ and $d_0,\ell_w\ge0$ are as in~\cite[Sec.~VIII-F]{ali}, and $q_\epsilon>0$ under the stated domain and gain conditions therein with \(K_N\) replaced by \(\gamma_zK_N\), while $\gamma_z>0$. Moreover, $\gamma_H>0$, and the uniform bounds $\norm{D_{\Th}(\widetilde A\,\widehat A^\dagger W_r^\star)}\le b_h$, $\norm{\widetilde A}_F\le\Delta_A$, and $\norm{(DA_{\Th})^{-1}}\le\sigma_D^{-1}$ hold with $b_h,\Delta_A\ge0$, $\sigma_D>0$. Applying the comparison argument of~\cite[Sec.~VIII-E]{ali} gives $\mathcal V_\perp(t)\le e^{-q_\epsilon t/(2c_2)}\mathcal V_\perp(0)+\bigl(1-e^{-q_\epsilon t/(2c_2)}\bigr)R_{\rm acq}$. The acquisition tube $\{\mathcal V_\perp\le R_{\rm acq}\}$ is thus locally uniformly exponentially stable for the closed-loop system defined by~\eqref{track} and~\eqref{update}, making the tracking errors in~\eqref{track} uniformly bounded, including for empty or rank-deficient histories. The estimates $\Th(t)$ and the constant true parameter $\Theta$ remain in their compact admissible range, defined in~\cite[Prop.~3]{ali}.

Now, suppose that, for some finite $t_H$, the retained history becomes uniformly informative (full row rank) and remains bounded, satisfying $\sigma_n(U(t))\ge\sigma_H>0$ and $\sigma_1(U(t))\le\bar\sigma_U<\infty$ for all $t\ge t_H$. Let the acquisition stop at $t_H$ and the informative history be retained unchanged, i.e. $U(t)=U(t_H)$ and $Y(t)=Y(t_H)$ $\forall t\ge t_H$. Under the stated assumptions and the gain conditions derived below, the following argument establishes local exponential convergence of the tracking and parameter errors to zero from $t_H$ onward. Consider $\mathcal W:=\mathcal V_x+c_HJ_H(\Th)$, with $c_H>0$, where $\mathcal V_x$ denotes the tracking storage of $\mathcal V_\perp$ as in~\cite[Eq.~(17)]{ali}. Exact records and the uniform rank condition make $\mathcal W$ positive definite in $(x,\widetilde A)$ and vanish at the zero error equilibrium $(x,\widetilde A)=(0,0)$. Substituting $\dot{\mathcal V}_x$, the bound in~\cite[Eq.~(20)]{ali}, $\norm{u}\le\bar u$, and $\norm{z}\le c_z\norm{x}$ gives $\dot{\mathcal W}\le-\lambda_{\min}(\mathcal Q_x)\norm{x}^2+c_z\bar u\norm{x}\norm{\widetilde A}_F+c_H\dot J_H$, where $c_z=\norm{C_z}$ and $z=C_zx$ as in~\cite{ali}. Moreover, since $\dot J_H\le-\gamma_Ha_H\norm{\widetilde A}_F^2+\gamma_zb_H\norm{x}\norm{\widetilde A}_F$, where $a_H:=\frac{\sigma_D^2\lambda_{\min}(K)^2\sigma_H^4}{\bar\sigma_D^2\lambda_{\max}(K)\bar\sigma_U^2+\lambda}$, $b_H:=\bar\sigma_D^2\lambda_{\max}(K)\bar\sigma_U^2\bar u c_z$, and $\norm{DA_{\Th}}\le\bar\sigma_D$ uniformly, we have $\dot{\mathcal W}\le-\lambda_{\min}(\mathcal Q_H)\bigl(\norm{x}^2+\norm{\widetilde A}_F^2\bigr)$, where $\mathcal Q_H:=\begin{bmatrix}\lambda_{\min}(\mathcal Q_x)&-\frac{c_z\bar u+c_H\gamma_zb_H}{2}\\-\frac{c_z\bar u+c_H\gamma_zb_H}{2}&c_H\gamma_Ha_H\end{bmatrix}\succ0$, where $\lambda_{\min}(\mathcal Q_x)$ given in \cite{ali}, provided the gains and $c_H$ satisfy $4 \lambda_{\min}(\mathcal Q_x) c_H\gamma_Ha_H>(c_z\bar u+c_H\gamma_zb_H)^2$.

Finally, the quadratic bounds on $\mathcal V_x$ and $J_H$ give $c_{H,1}\bigl(\norm{x}^2+\norm{\widetilde A}_F^2\bigr)\le\mathcal W\le c_{H,2}\bigl(\norm{x}^2+\norm{\widetilde A}_F^2\bigr)$, where $c_{H,1}:=\frac12\min\{\lambda_{\min}(\mathcal P_x),c_H\lambda_{\min}(K)\sigma_H^2\}>0$ and $c_{H,2}:=\frac12\max\{\lambda_{\max}(\mathcal P_x),c_H\lambda_{\max}(K)\bar\sigma_U^2\}$, where $\mathcal P_x$ given in~\cite[Eq.~(17)]{ali}. Consequently, $\dot{\mathcal W}\le-\frac{\lambda_{\min}(\mathcal Q_H)}{c_{H,2}}\mathcal W$, and integration gives $\mathcal W(t)\le e^{-\lambda_{\min}(\mathcal Q_H)(t-t_H)/c_{H,2}}\mathcal W(t_H)$ for all $t\ge t_H$. By the local smooth invertibility of the diffeomorphism $A$, we conclude that local exponential convergence of $(x,\Th)$ to $(0,\Theta)$ from $t_H$ onward results, while the preceding acquisition estimate guarantees uniform boundedness from the initial time $t_0<t_H$. The acquisition bound connects this estimate to the initial
condition by $\mathcal W(t_H)\le{}
 \frac{\lambda_{\max}(\mathcal P_x)}{2c_1}\max\{\mathcal V_\perp(0),R_{\rm acq}\}+\frac{c_H}{2}\lambda_{\max}(K)\bar\sigma_U^2\Delta_A^2$.
All constants are independent of $t_H$ under the stated uniform
bounds. 
\end{proof}

\section{Numerical Simulations}\label{sec:sim}

To validate our approach, we simulate full-pose tracking maneuvers for two robots: the eight-rotor
omnidirectional Octarotor~\cite{veenstra} and the fully-actuated Hexarotor~\cite{Hex}, for 10 seconds starting from large non-zero tracking errors and allocation parameter errors, in presence of Gaussian state and measurement noise, and random external wrench disturbances and input saturation at $\pm$ 220 Hz. Figure~\ref{fig:simulations} reports the results of the simulations. The tracking errors are computed from $e_p=p_b-p_d$, $e_R=\operatorname{Log}(R_d^\top R_b)^\vee$, $\Delta v=\dot p_b-\dot p_d$, and $\Delta\omega=\omega_b-R_b^\top R_d\omega_d$. Translation errors and $R_b\rho_f$ are in world coordinates, $e_R$ is in the desired frame, while $\Delta\omega$ and $\rho_\tau$ are in the body frame. Relative physical parameter errors are evaluated by $E_{m,j}=100\,\arccos(\widehat m_j^\top m_j)/\vartheta_j$, $E_{\beta,j}=100\, \|\mathsf P_{\widehat m_j\to m_j}\widehat\beta_j-\beta_j\| /\|\beta_j\|$, and $E_{c,j}=100\,|\widehat c_j-c_j|/c_j$, with $\mathsf P$ denoting parallel transport.

Both robots have mass $m_b=1.625\,\mathrm{kg}$, inertia
$J=0.0113I_3\,\mathrm{kg\,m^2}$, and true aerodynamic coefficients
$c_{f,0}=1.9\times10^{-4}\,\mathrm{N/Hz^2}$ and
$c_{\tau,0}=(0.015\,\mathrm{m})c_{f,0}$, with $g=9.81\,\mathrm{m/s^2}$. The plant uses the true allocation
map constructed as follows. For $j=1,\ldots,n$, the true rotor coefficients are
$c_{f,j}=c_{f,0}(1+0.06\cos(2\pi j/n))$ and
$c_{\tau,j}=c_{\tau,0}(1+0.09\sin(2\pi j/n))$.
The thrust direction $m_j$ has polar tilt $\vartheta_j$ from $+e_3$,
and $\beta_j=r_j\times m_j$. For the omnidirectional Octarotor
($n=8$), $L=0.125\,\mathrm{m}$, $\vartheta_j=50^\circ$,
$\|\beta_j\|\simeq0.21596\,\mathrm{m}$, and $k_j=(-1)^j$. For the fully actuated Hexarotor
($n=6$), $L=\|\beta_j\|=0.36\,\mathrm{m}$, $\vartheta_j=20^\circ$,
and $k_j=(-1)^{j-1}$. The initial tracking errors are $e_p=(0.40,-0.30,-0.65)^\top\,\mathrm{m}$,
$e_R=(20^\circ/\sqrt{6})(1,-1,2)^\top$,
$\Delta v=(0.15,-0.12,0.10)^\top\,\mathrm{m/s}$, and
$\Delta\omega=(4,-4,6)^\top\,\mathrm{deg/s}$. We initialize the
momentum observer with $\widehat\Pi_b(0)=\mathbb I V_b^{\rm meas}(0)$. Table~\ref{tab:setup} lists the
signed initial relative errors in $\vartheta_j$, $\|\beta_j\|$,
$c_{f,j}$, and $c_{\tau,j}$ for each rotor. Their magnitudes range
from $53\%$ to $95\%$.

Each position, roll, pitch, and yaw reference component follows
$b(t)=b_0+a e^{-0.015t}\sin(2\pi f t+\varphi)$, with offsets
corresponding to position $(0,0,1.6)^\top\,\mathrm{m}$ and level
attitude. The Octarotor position and attitude amplitudes are
$(0.05,0.045,0.035)\,\mathrm{m}$ and $(6,7,6.5)^\circ$, respectively.
The Hexarotor uses $0.62$ times these amplitudes. Both robots use
position frequencies $(0.33,0.45,0.57)\,\mathrm{Hz}$ and position
and attitude phases $(0.2,1.3,2.4)\,\mathrm{rad}$ and
$(0.4,1.7,2.8)\,\mathrm{rad}$, respectively. The attitude frequencies
are $(0.83,1.09,1.31)\,\mathrm{Hz}$ for the Octarotor and
$(1.63,2.07,2.51)\,\mathrm{Hz}$ for the Hexarotor. We deliberately choose this small-amplitude maneuver to assess whether the adaptive law can identify the allocation map during pose tracking when the reference motion provides limited excitation.

For both robots, we set $K_e=\operatorname{diag}(12I_3,3,3,4)$,
$K_s=\mathbb I\operatorname{diag}(75I_3,8,8,9)$, $L_\Pi=12I_6$,
$\alpha=1$, $P_\Pi=I_6$, and $H=0.05I_6$. The learning gains are
$\gamma_z=0.075$, $\gamma_H=18$, and $\lambda=0.004$, with metric
weights $(\gamma_m,\gamma_\beta,\gamma_f,\gamma_\tau)=(1,1,1,0.15)$. During adaptation the drag metric weight is $\gamma_\tau/w_{\tau,j}$. To limit the effect of initial thrust-direction errors, $w_{\tau,j}=10^{-10}$ on $[5,5.25]$~s, increases smoothly on a logarithmic scale to one at $5.5$~s, and remains one thereafter. $K=100I_6$ weights the residuals, ordered as moment followed by force. The projection \cite{ali} parameters
are $(\sigma_-,\sigma_+,B_{\max},\kappa_B)=(10^{-5},35,0,20)$. At $1\,\mathrm{kHz}$, we draw independent
zero-mean Gaussian measurement noise with component standard deviations
of $0.0005\,\mathrm{m}$ for position, $0.035^\circ$ for local attitude,
$0.002\,\mathrm{m/s}$ for linear velocity, $0.008^\circ/\mathrm{s}$
for angular velocity, and $0.001\,\mathrm{m/s^2}$ for specific force.
We also apply independent zero-mean Gaussian body moment and force
disturbances with component standard deviations of $10^{-4}\,\mathrm{N\,m}$
and $0.002\,\mathrm{N}$, respectively, holding each draw for $10\,\mathrm{ms}$.

\begin{table}[!t]
\centering
\caption{Signed initial rotor-parameter deviations (\%).}
\label{tab:setup}
\footnotesize
\setlength{\tabcolsep}{3pt}
\begin{tabular*}{\columnwidth}{@{\extracolsep{\fill}}c r r r r r@{}}
\toprule
& & \multicolumn{2}{c}{$\|\beta_j\|$} & & \\
\cmidrule(lr){3-4}
$j$ & $\vartheta_j$ & Octarotor & Hexarotor & $c_{f,j}$ & $c_{\tau,j}$ \\
\midrule
1 & $-80$ & $-71$ & $-71$ & $-74$ & $+76$ \\
2 & $+81$ & $-77$ & $-77$ & $+75$ & $-94$ \\
3 & $-77$ & $-75$ & $+75$ & $-70$ & $+90$ \\
4 & $+82$ & $-69$ & $-69$ & $+68$ & $+71$ \\
5 & $+60$ & $+94$ & $+94$ & $+86$ & $-84$ \\
6 & $+60$ & $+88$ & $-88$ & $+89$ & $+53$ \\
7 & $+59$ & $+89$ & ---   & $+88$ & $-73$ \\
8 & $+61$ & $+95$ & ---   & $+88$ & $+77$ \\
\bottomrule
\end{tabular*}
\par\smallskip
{\raggedright
For rotors~1-6, both robots share the deviations in $\vartheta_j$,
$c_{f,j}$, and $c_{\tau,j}$.\par}
\end{table}

Figure~\ref{fig:simulations} shows the tracking errors, the momentum-observer errors $e_\Pi$, and the rotor-parameter estimates before and after the adaptation starts at $5$\,s. Before adaptation, the position and attitude RMS errors on $[0,5)$\,s are $0.292$\,m and $33.2^\circ$ for the Octarotor and $0.246$\,m and $23.5^\circ$ for the Hexarotor. After adaptation starts, the tracking errors fall below $1$\,cm and $1^\circ$ within $0.851$\,s and $1.016$\,s, respectively, and on $[8,10]$\,s the position and attitude RMS errors are $0.068$\,mm and $0.0042^\circ$ for the Octarotor, and $0.051$\,mm and $0.0054^\circ$ for the Hexarotor. On the Hexarotor, all rotor-parameter errors are below $2\%$ from $6.08$\,s on and below $1\%$ at $10$\,s. On the Octarotor, the worst-rotor errors in the thrust direction, moment arm, and thrust coefficient settle below $0.7\%$, whereas the worst reaction-drag coefficient error decreases to $6.2\%$ by $10$\,s. Although the desired reference trajectory provides limited excitation, the significant error reduction over $[8,10]$\,s, which includes the interval after the acquisition ends at $9$\,s, demonstrates the effectiveness of our approach under non-ideal conditions.

\section{Conclusion}
\label{sec:allocation-identification-conclusion}
We identified the allocation map of a fully actuated multirotor during pose tracking using integral concurrent learning adaptive control with a damped Riemannian Gauss-Newton update. This adaptive law respects the parameter's natural manifold and preserves full row rank of the estimated map throughout the motion. For constant rotor parameters, exact records, and a feasible reference, we proved local uniform exponential convergence to a bounded tube during acquisition. Retaining a finite history whose input averages span the rotor-input space yields local uniform exponential convergence of tracking, momentum-observer, and parameter errors to zero without persistent excitation. Simulations included Gaussian measurement noise, wrench disturbances, and initial rotor-parameter errors of 53-95\%, with no added null-space excitation. From the pre-adaptation interval \([0,5)\)~s to the final interval \([8,10]\)~s, position and attitude RMS errors each decreased by more than 99.97\% on both robots whereas the RMS relative error across rotor parameters decreased by about 95\%. This paves the road to future research on employing rapid online identification of the allocation map for more accurate task performance in challenging operating conditions such as regulating contact forces during close surface inspection, tracking a trajectory with a degraded rotor, or transporting a shared payload in another vehicle's wake.

\bibliographystyle{IEEEtran}
\bibliography{Bibliography}

\end{document}